%% file: main.tex
\documentclass[journal]{IEEEtran}
\IEEEoverridecommandlockouts

\usepackage{amsmath}
\usepackage{amssymb,amsfonts}

\usepackage{amsthm}
\usepackage{booktabs}
\usepackage{tabularx}
\usepackage{array}
\usepackage{xcolor}
\usepackage{cite}
\usepackage{xspace}
\usepackage{hyperref}
\usepackage{graphicx}
\usepackage{flafter}
\usepackage{tikz}
\usetikzlibrary{arrows.meta,positioning,calc,fit}

\definecolor{accentblue}{RGB}{20, 68, 132}
\hypersetup{
  colorlinks=true,
  linkcolor=accentblue,
  citecolor=accentblue,
  urlcolor=accentblue
}

\newtheorem{definition}{Definition}
\newtheorem{theorem}{Theorem}

\newcommand{\system}{\textsc{HistBound}\xspace}
\newcommand{\SPI}{\textsc{SPI}\xspace}
\newcommand{\CSI}{\textsc{CSI}\xspace}

\newcommand{\allow}{\mathsf{ALLOW}}
\newcommand{\deny}{\mathsf{DENY}}

\begin{document}

\title{\system: Checking and Enforcing Authorization History Scopes for Persistent LLM Agents}
\author{Yinbo Yu, Jiehao Zhang, Jing Fang, Sai Xu, Chunwei Tian, and Qi Zhu
\thanks{Y. Yu, J. Zhang, and Q. Zhu are with the College of Artificial Intelligence, Nanjing University of Aeronautics and Astronautics, Nanjing, Jiangsu, 210016, China}
\thanks{J. Fang is with the School of Data and Intelligent Policing Technology, Jiangsu Police Institute, Nanjing, Jiangsu, 210031, China.}
\thanks{S. Xu is with the Department of Electronic and Electrical Engineering, University College London, WC1E 7JE, London, UK}
\thanks{C. Tian is with the School of Computer Science and Technology, Harbin Institute of Technology, Harbin, Heilongjiang, 150001, China.}
}
\maketitle

\begin{abstract}
Persistent large language model (LLM) agents execute consequential tool-driven actions across tasks, runtime sessions, worker handoffs, and process failures. Authorizing these actions requires tracking prior approvals, protected data accesses, and cumulative resource use. However, the relevant history depends on each policy's logical authorization scope, which may not align with runtime session or principal identities. Binding authorization state to a narrower scope fragments shared histories and may permit unauthorized actions, while binding it to a broader scope merges unrelated histories and may deny legitimate requests. To address this problem, we present \textsc{HistBound}, a framework for checking and enforcing authorization-history scopes. \textsc{HistBound} makes each policy's logical history owner explicit and verifies that monitored events, storage keys, and lifecycle transitions preserve the intended scope. It further applies domain scope invariants to identify cases where structurally consistent mappings violate the policy's intended business scope. At runtime, \textsc{HistBound} uses transactional gates to mediate external effects, coordinate concurrent reservations, and reconcile failures using authenticated provider evidence when available. We evaluate \system using a 2,304-episode benchmark, native agent SDKs, stateless MCP retry flows, policy-session bridges, LLM workloads, and multi-process fault injection. The results show that \textsc{HistBound} detects structural misconfigurations and the evaluated domain-scope errors while preventing unauthorized provider commits across the tested agent lifecycles.

\end{abstract}


\section{Introduction}

Large language model (LLM) agents operate as persistent systems that plan multi-step workflows, invoke external tools, delegate subtasks across workers, and resume execution across sessions and process failures \cite{li2025hello,wu2026ask,langgraph_persistence,openai_sessions}. Acting on behalf of users and organizations, their tool invocations read confidential data, modify shared resources, and commit external financial or administrative operations. Governing such authority requires \emph{stateful authorization}, which conditions access decisions on security-relevant execution history: prior approvals, protected data reads, action ordering, and cumulative spending \cite{provenact2026,tong2026aid,caplease2026,syros2026saga}.

Existing agent-oriented mechanisms enforce complementary runtime properties when supplied with appropriate history scopes. Dogwood \cite{dogwood_reference} and Amazon Bedrock AgentCore \cite{aws_policy_session} evaluate temporal rules over events grouped within an application-specified policy session. MasuGate \cite{provenact2026} coordinates concurrent actions against declared mutable policy state, CapLease \cite{caplease2026} prevents semantic replay of consumable approvals via durable leases, and AID-Guard \cite{tong2026aid} revalidates approval-to-effect lineage at commit time. Meanwhile, stateless tool-transport protocols, such as MCP \cite{mcp2026stateless}, support horizontally scalable deployments without relying on transport-level sessions or stream resumption. Although these mechanisms address important aspects of stateful authorization, their correctness depends on a common prerequisite: each policy must be evaluated against the authorization history corresponding to its intended logical scope.

This prerequisite becomes challenging in persistent agent workflows, where multiple policies with different history scopes govern the same execution path. For example, a cumulative spending limit may belong to a multi-task \emph{grant}, an information-flow restriction to an individual \emph{task}, and a one-shot authorization to a specific \emph{approval}. If a grant-wide spending limit is keyed by task or runtime session, spending is distributed across separate histories, potentially allowing the cumulative limit to be exceeded. We refer to this failure as \emph{history fragmentation}. Conversely, if a task-local disclosure restriction is keyed by principal, histories from independent tasks are merged, potentially denying otherwise authorized actions. We call this failure \emph{history coupling}. Both failures can arise from incorrect identity bindings, event routing, or lifecycle reset configurations, even when the underlying enforcement engine provides durable storage and serializable state transitions. Consequently, reliable stateful authorization requires explicit control over which execution histories belong together and which must remain isolated.

To address this challenge, we present \system, a framework that makes authorization-history ownership explicit and independent of runtime execution boundaries. \system assigns each policy a logical history owner and checks whether the deployed event scope and storage key identify the same histories. We use \emph{Session-Partition Invariance (SPI)} to express decision stability across runtime repartitioning and \emph{Continuity-Scope Isolation (CSI)} to express independence between distinct owners. Together with the required owner-to-key correspondence, these properties capture the history boundaries that enforcement must respect. Before deployment, we use \emph{typed continuity contracts} to declare owners, monitored subjects, keys, and lifecycle transitions, and compile these declarations against authenticated identity evidence and supported domain scope requirements. At runtime, \system binds proposed actions to trusted identities and enforces the accepted mappings through transactional gates. The same policy histories therefore govern external effects after session changes, concurrent execution, failures, retries, and upgrades.

Our contributions are fourfold:
\begin{itemize}
  \item We characterize history fragmentation and coupling through owner-to-key correspondence, \SPI, and \CSI, establish sufficient conditions and witness-relative failure cases, and study scope requirements in 45 documented stateful policies alongside persistence bindings in 16 open-source agent frameworks, applications, and MCP gateways.
  \item We develop typed continuity contracts, a three-valued compiler backed by automated relational-immutability extraction, and domain scope invariants that detect both structural contradictions and coherent scope misconfigurations prior to deployment.
  \item We design version-pinned transactional gates supporting atomic multi-policy reservation, receipt-verified crash reconciliation across stateless retries, bounded pending holds, and fenced version migrations.
  \item Across \texttt{PersistAuthBench} (2,304 episodes), native LangGraph and OpenAI Agents SDK lifecycles, stateless MCP retry and handle-tampering suites, AgentCore session bridges, MasuGate procurement cells, LLM agent workloads, and multi-process fault injection, \system detects the structural and supported domain-scope errors pre-deployment and prevents unauthorized provider commits at runtime.
\end{itemize}

\section{Background and Motivation}

\subsection{Agent Lifecycles and Runtime Boundaries}

Persistent agent executions involve two distinct identifier classes: \emph{delegated authority identifiers} and \emph{runtime execution identifiers}. A \emph{principal} denotes an authenticated actor; a \emph{grant} delegates bounded authority spanning multiple tasks; a \emph{task} denotes a single logical objective or workflow instance; and an \emph{approval} authorizes a specific action or effect under stated conditions. Runtime execution identifiers---such as a thread ID, session ID, or worker process ID---identify transient execution containers used for checkpointing, context management, and worker handoff \cite{microsoft_durable,langgraph_persistence,openai_sessions}.

Checkpointing, delegation, and failover can change runtime identifiers without terminating the underlying grant or task. Conversely, long-lived background workers and shared gateways multiplex distinct tasks or grants over one execution channel. This separation is further illustrated by the MCP \texttt{2026-07-28} Streamable HTTP specification \cite{mcp2026stateless}, which removes protocol-level sessions while allowing applications to maintain state across requests. Consequently, runtime execution boundaries do not necessarily correspond to the logical history boundaries required by stateful authorization policies.

\subsection{Stateful Authorization and History Ownership}

Stateful authorization requires a policy $P$ to consider what has happened before, rather than evaluating each action in isolation. Let $\tau=\langle e_1,\ldots,e_n\rangle$ denote a sequence of security-relevant events. For one logical history instance, a policy monitor $M_P$ maintains a state summary $q_i$ and processes event $e_i$ as
\begin{equation}
    (d_i,q_{i+1}) = M_P(q_i,e_i), \qquad d_i\in\{\allow,\deny\}.
    \label{eq:monitor}
\end{equation}
The summary may record protected data reads, prior approvals, cumulative spending, or consumed authorizations. Typical agent policies restrict disclosure after a protected read (\emph{co-occurrence}), require approval before an external effect (\emph{ordering}), limit cumulative spending (\emph{budget}), or prevent repeated use of an approval (\emph{consumption}).

Different policies have long required different histories. Chinese Wall policies track a principal's prior reads \cite{chinesewall1989}, task-based authorization follows workflow tasks \cite{tbac1997}, and usage control maintains mutable authorization attributes~\cite{ucon}. Persistent agents bring these different scopes together within the same execution workflow, where replanning, delegation, retries, and recovery may separate earlier events from subsequent actions. Existing mechanisms provide important enforcement capabilities: AgentCore~\cite{aws_policy_session} maintains policy histories within application-selected sessions, while CapLease~\cite{caplease2026} uses durable authorization state to prevent approval replay across lifecycles. However, correctly maintaining a history also requires determining \emph{whose history each policy should remember}, particularly when multiple policies with different scopes govern the same actions.

We refer to this logical scope as a policy's \emph{history owner}, whose relevant events belong to the same monitor state regardless of runtime session boundaries. Consider a grant with a cumulative spending limit of 100 units. After Task~A spends 60 units, a subsequent purchase of 60 units by Task~B under the same grant must be denied, even if Task~B executes in a new session. If the budget monitor is keyed by task or session, it forgets the earlier spending and may allow both purchases. This \emph{history fragmentation} causes a false allow. Conversely, consider a task-local policy that prohibits external disclosure after reading confidential data. If Task~A reads protected data, an unrelated Task~B should not inherit that restriction merely because both tasks share the same principal. Keying the monitor by principal incorrectly combines their histories, causing \emph{history coupling} and potentially a false denial. Thus, the same agent may require different history owners for different policies.

Correct history ownership extends beyond selecting a persistent storage key. A policy must observe the events belonging to its intended owner and retain the resulting state until an authorized lifecycle transition permits a reset or replacement. For example, a grant-keyed budget monitor can still miss expenditures if it observes only one task, while a session-triggered reset can erase spending history that should persist across sessions. Therefore, \emph{state identity, monitored event scope, and lifecycle reset behavior} must remain consistent with each policy's logical history owner.

\begin{table*}[t]
\centering
\caption{History-scope requirements of 45 policies and state bindings in 16 agent repositories. The samples are analyzed independently.}
\label{tab:ecosystem}
\small
\setlength{\tabcolsep}{5pt}
\renewcommand{\arraystretch}{1.12}
\vspace{-3mm}

\begin{minipage}[t]{0.45\textwidth}
\vspace{0pt}
\centering
\textbf{(a) Policy Demand ($n=45$)} \par\vspace{3pt} \begin{tabularx}{\linewidth}{@{}Xr@{}}
\toprule
\textbf{Required History Scope} & \textbf{Policies} \\
\midrule
Composite multi-coordinate & 18 (40.0\%) \\
Single authority entity & 19 (42.2\%) \\
Authenticated policy session & 8 (17.8\%) \\
\bottomrule
\end{tabularx}
\end{minipage}
\hfill
\begin{minipage}[t]{0.45\textwidth}
\vspace{0pt}
\centering
\textbf{(b) Persistence Supply ($n=16$)}
\par\vspace{3pt}
\begin{tabularx}{\linewidth}{@{}Xr@{}}
\toprule
\textbf{Observed State Binding} & \textbf{Repositories} \\
\midrule
Runtime session / thread & 8 (50.0\%) \\
Separate thread / user stores & 2 (12.5\%) \\
Principal / client identity & 2 (12.5\%) \\
Other static / stateless / mixed & 4 (25.0\%) \\
\bottomrule
\end{tabularx}
\end{minipage}
\end{table*}

\subsection{Empirical Study of Scope Demand and Persistence Supply}

Stateful policies and agent infrastructure approach authorization history from different perspectives. A policy determines which prior events should influence authorization decisions, while agent infrastructure provides the identities and persistence mechanisms used to maintain that history. To examine this relationship, we analyze two independent datasets in Table~\ref{tab:ecosystem}. For policy demand, we extract 45 distinct history-dependent authorization rules from cloud and agent governance documentation (e.g., Amazon Bedrock AgentCore, AWS IAM, and AWS KMS), workflow and credential platforms (e.g., GitHub and HashiCorp Vault), standards and regulations (e.g., OAuth, OIDC, SAML, and PSD2), and classical access-control research (e.g., Chinese Wall and UCON). These rules have identifiable prior-state dependencies and source-grounded history scopes, but with different semantics. For persistence supply, we inspect 16 open-source repositories, comprising six agent runtime and persistence components (e.g., LangGraph and OpenAI Agents SDK), four multi-agent applications (e.g., Solace Agent Mesh and Agent Service Toolkit), and six MCP gateways (e.g., IBM MCP Context Forge and agentgateway).

\textbf{Policy Demand.}
The 45 policies span 34 distinct history-scope expressions. Among them, 18 (40.0\%) require composite scopes involving multiple identity coordinates, such as \texttt{workflow\_job+environment} or \texttt{token+owner+spender}. Another 19 (42.2\%) associate authorization histories with individual authority entities, including grants, approvals, tokens, and workflows. The remaining 8 (17.8\%) explicitly use authenticated policy-session scopes. These observations show that stateful authorization histories often follow logical authority relationships rather than the runtime sessions in which actions execute.

\textbf{Persistence Supply.}
We examine the persistence schemas, identity bindings, and authorization guards exposed by the 16 repositories. Eight (50.0\%) primarily bind state to runtime sessions or threads, while two (12.5\%) provide separate thread-level checkpoints and user-wide stores without coordinating intermediate policy-owner scopes. Two (12.5\%) rely on coarse principal or client identities, and the remaining four (25.0\%) use static, stateless, or mixed bindings. None of the inspected repositories explicitly verifies the relationships among policy owners, monitored subjects, storage keys, and lifecycle resets before deployment. Together, these observations reveal a gap between the history scopes required by stateful policies and the persistence bindings exposed by agent infrastructure. Developers must therefore establish and maintain these relationships themselves, particularly when agent execution crosses session, task, or process boundaries.

\section{Overview of \system}

\subsection{Setting and Threat Model}

\system mediates history-dependent tool operations with external side effects, such as purchases, data disclosures, and approval consumption. We consider two threat sources:
\begin{enumerate}
  \item \textbf{Model-level adversary:} Corrupted context, prompt injection, or poisoned agent memory \cite{eal,fragfuse} enables the LLM to manipulate plans, tool arguments, model-visible state handles, retry timing, and unprivileged session, thread, or worker transitions. Untrusted inputs cannot create grants, forge approvals, or reset monitor state. An agent may request subtasks, but a trusted orchestrator authorizes their creation and authenticates their identities and parent authority.
  \item \textbf{Deployment misconfiguration:} An operator configures a policy's storage key, monitor subject, event filter, or reset trigger to a scope that contradicts internal identity relations or independently approved organizational requirements. Policy authorities approve intended history scopes separately from deployment bindings.
\end{enumerate}

\subsection{Assumptions and Design Goals}

We assume that all protected tool effects pass through a trusted gateway. We rely on trusted adapters to authenticate policy-relevant identities, logical operation instances, and lifecycle events (e.g., through sender-constrained OAuth tokens, RFC 8693 token exchange~\cite{jones2020oauth}, and pinned registries), and to record canonical observations and verified effect outcomes in transactional storage~\cite{sqlite_transactions,postgresql_transactions}. We further assume that the admitted schema, binder, and relational immutability evidence $\Gamma_P$ remains valid within its pinned revision. Upon version changes, \system revalidates the evidence or fences stale policy epochs. For external providers, \system relies on stable idempotency identifiers or authenticated receipt queries to resolve uncertain outcomes; otherwise, it conservatively retains unresolved dispatches under bounded holds.

Under these assumptions, we establish three design goals:
\begin{itemize}
  \item \textbf{G1 (Policy-scoped continuity):} Match each policy's history key to its intended owner, preserve decisions across runtime repartitioning (\SPI), and isolate independent owners (\CSI).
  \item \textbf{G2 (Checked deployment):} Verify pre-deployment equivalence among owner, monitor subject, and storage key alongside reset and version safety, separating proven contradictions (\texttt{REJECT}) from insufficient evidence (\texttt{UNRESOLVED}) and enforcing domain scope invariants.
  \item \textbf{G3 (Dependable realization):} Apply the accepted mapping when deciding and recording provider effects under supported concurrency and failure conditions.
\end{itemize}

\subsection{Architecture and Contract-to-Effect Flow}

\input{figure/architecture}

As shown in Fig.~\ref{fig:overview}, \system carries each policy's history ownership from deployment into tool execution. In the control plane, a typed continuity contract declares the logical owner, monitored subject, and authorized lifecycle transitions. \system checks whether these declarations agree with the deployed state key and event scope under authenticated evidence $\Gamma_P$. It also checks supported domain scope requirements and reset rules. The compiler returns \texttt{REJECT} for proven contradictions, \texttt{UNRESOLVED} when evidence is insufficient, and \texttt{ACCEPT} only when the obligations are established. An accepted artifact pins the verified mapping to its policy version.

In the enforcement plane, \system resolves each proposed action to authenticated identities and canonical events. It then evaluates every applicable policy against the history selected by its verified owner rather than the current runtime session. For example, a purchase by Task~B under Grant~G uses G's cumulative budget history, while an applicable task-local rule uses B's own history. \system jointly reserves compatible monitor transitions before dispatching the external effect and uses provider receipts to finalize or reconcile the outcome. Thus, the mapping checked before deployment remains the one used at the effect boundary, including after worker handoffs and client retries.

\section{Design and Formal Model}

\subsection{Formal Continuity Model}

Stateful authorization depends on which events a policy remembers and whether its monitor retains enough information to evaluate them. We distinguish these requirements as \emph{history ownership} and \emph{monitor sufficiency}.

Let $C$ be the authenticated contexts admitted under deployment evidence $\Gamma_P$, and let $\tau=\langle(c_1,e_1),\ldots,(c_n,e_n)\rangle$ be a trace of canonical observations, effect outcomes, and lifecycle events. For policy $P$, we write $c\equiv_P c'$ when its intended semantics require two contexts to share one authorization history. The storage key $\kappa_P$ must preserve this relation:
\begin{equation}
  \forall c,c'\in C,\quad
  \kappa_P(c)=\kappa_P(c')
  \iff c\equiv_P c'.
  \label{eq:realization}
\end{equation}
The equivalence rules out both fragmentation, where one owner is split across keys, and coupling, where distinct owners share a key. In deployment, \system works with a declared owner projection $\Omega_P$. It checks the deployed key and monitor subject against the partition defined by $\Omega_P$, then uses domain scope constraints and independently approved policy intent where available to assess the declaration itself. This distinction matters because a structurally consistent declaration may still represent the wrong business scope.

We assume each policy uses a deterministic, \emph{sufficient} monitor $M_P$: for every owner-local event history, its summary produces the same authorization decisions and subsequent state as the full-history policy. Standard monitors can represent protected reads with bitsets, ordering with finite states, spending with counters, and approval consumption with sets of used identifiers. \system therefore checks which events reach an existing monitor without changing the monitor's policy semantics.

\subsection{Typed Continuity Contracts and Domain Scope Invariants}

\begin{figure}[t]
\centering
\fbox{
\begin{minipage}{0.93\columnwidth}
\ttfamily\footnotesize
policy GrantBudget \\
\quad applies: submit\_order \\
\quad owner: Grant(grant\_id) \\
\quad subject: Grant(grant\_id) \\
\quad monitor: Budget(grant\_limit) \\
\quad reset: CloseGrant(issuer, grant\_id)
\end{minipage}
}
\caption{
Illustrative continuity contract for a grant-wide spending limit (abbreviated syntax).
}
\label{fig:policy-ir}
\end{figure}

We use a \emph{typed continuity contract} to record how a deployment identifies and maintains each policy's authorization history. Fig.~\ref{fig:policy-ir} illustrates a grant-wide budget, while the contract has the general form
\begin{equation}
  \mathcal{C}_P =
  (\mu_P, \Omega_P, \sigma_P, M_P, \rho_P, V_P),
  \label{eq:contract}
\end{equation}
Here, $\mu_P$ defines policy applicability, $\Omega_P$ the declared owner, and $\sigma_P$ the subject of events processed by monitor $M_P$. The remaining fields specify authorized resets $\rho_P$ and version transitions $V_P$. \system either derives a canonical history key $\kappa_P$ from the owner or checks an imported application key. Separating owner, subject, and key allows \system to detect cases in which a policy stores state under one scope but observes events from another.

\system checks these relationships against authenticated evidence $\Gamma_P$, including identity bindings, verified immutable relations, admissible counterexamples, and pinned schema or binder revisions. This evidence determines which relationships remain valid across the policy lifecycle. A database snapshot alone does not establish that an identity binding will remain unchanged.

A contract can be internally consistent yet declare the wrong business scope. A grant-wide budget, for instance, may use \texttt{task\_id} consistently for its owner, subject, and key while still missing purchases from other tasks. \system obtains domain scope constraints $\Phi_{\mathrm{dom}}$ from version-bound requirements approved independently of deployment bindings. A trusted policy identity selects the applicable requirements for each supported policy family. Here, $X\Leftrightarrow_\Gamma Y$ means that two identity projections define the same history partition under the admitted evidence:

\begin{enumerate}
  \item \emph{Grant-wide budget:} \system requires $\Omega_P \Leftrightarrow_\Gamma (\texttt{grant\_id},)$. A key containing both grant and task IDs would still split the budget. Separately defined grant-resource budgets use their approved composite scope.

  \item \emph{Approval consumption:} For approval-owned one-shot authorization, \system requires $\Omega_P \Leftrightarrow_\Gamma (\texttt{approval\_id},)$. A coarser record is permitted only when the contract explicitly tracks and verifies individual approval consumption within it.

  \item \emph{Task-local co-occurrence:} \system requires $\Omega_P \Leftrightarrow_\Gamma (\texttt{task\_id},)$, excluding principal-wide coupling and session-dependent fragmentation.
\end{enumerate}

\system permits reviewed exceptions only when an authenticated attestation is bound to the policy, its declared scope, and the relevant version. An accepted exception does not extend automatically to later scope changes.

\begin{table}[t]
\centering
\caption{Verification obligations for continuity contracts.}
\label{tab:obligations}
\small
\setlength{\tabcolsep}{4pt}
\renewcommand{\arraystretch}{1.12}
\begin{tabularx}{\columnwidth}{@{}lX@{}}
\toprule
\textbf{Obligation} & \textbf{Acceptance Condition} \\
\midrule
Owner authenticity & Authenticated $\Omega_P$ with lifecycle-stable identity. \\
Subject alignment & $\Omega_P \Leftrightarrow_\Gamma \sigma_P$. \\
Key alignment & Canonical key or $\Omega_P \Leftrightarrow_\Gamma \kappa_P$. \\
Events and resets & Complete owner event scope and authenticated resets. \\
Version safety & Reviewed migration or fail-closed epoch fencing. \\
Domain scope & $\Phi_{\mathrm{dom}}$ or reviewed, version-bound exception. \\
\bottomrule
\end{tabularx}
\end{table}

\subsection{Evidence-Relative Compilation}

\system uses authenticated evidence to check whether the declared owner, monitored subject, and storage key identify exactly the same histories. For typed identity tuples $X$ and $Y$, we write $X\Rightarrow_\Gamma Y$ when equality on $X$ implies equality on $Y$ for all contexts admitted by $\Gamma_P$. We use $X\Leftrightarrow_\Gamma Y$ when both directions hold. The compiler requires
\begin{equation}
  \Omega_P\Leftrightarrow_\Gamma\sigma_P,
  \qquad
  \Omega_P\Leftrightarrow_\Gamma\kappa_P.
  \label{eq:implications}
\end{equation}
The forward implications keep events from one owner together, preventing fragmentation. The reverse implications prevent different owners from sharing a history, avoiding coupling.

When the owner identity is authenticated and stable, \system synthesizes an injective key from $\Omega_P$. For imported subjects and keys, \system extracts dependencies from enforced schema constraints and authenticated binder relations, then computes attribute closure and checks admissible counterexamples. A dependency is lifecycle-stable only when version-pinned immutability evidence excludes relevant reassignment. For example, two tasks under one grant refute a task key for a grant-owned budget. A snapshot containing only one task cannot establish the required dependency, while a foreign key on \texttt{tasks.grant\_id} does not prevent reassignment without an enforced update guard. \system returns \texttt{UNRESOLVED} for unsupported obligations.

\system also checks that authenticated event routing covers the declared owner scope and that reset and version transitions preserve or explicitly replace its history. Table~\ref{tab:obligations} summarizes these obligations. A proven contradiction yields \texttt{REJECT}, missing evidence yields \texttt{UNRESOLVED}, and discharged obligations yield \texttt{ACCEPT}. For accepted contracts, \system pins the verified mapping, monitor, and lifecycle rules to an artifact consumed by the effect gate. This result establishes consistency with the \emph{declared} owner. Agreement with the intended business scope additionally depends on supported domain constraints or approved policy requirements.

%

\begin{table}[t]
\centering
\caption{Illustrative scope checking for a grant-wide budget. Two tasks under the same grant each request 60 units against a limit of 100.}
\label{tab:scope-example}
\footnotesize
\setlength{\tabcolsep}{3pt}
\begin{tabularx}{\columnwidth}{
@{}>{\raggedright\arraybackslash}X
>{\raggedright\arraybackslash}X
>{\raggedright\arraybackslash}X@{}}
\toprule
\textbf{Owner / Subject / Key}
& \textbf{Compilation}
& \textbf{Unchecked Outcome} \\
\midrule
Grant / Grant / Grant
& \texttt{ACCEPT}
& Correct deny \\
Grant / Grant / Task
& \texttt{REJECT}
& False allow \\
Task / Task / Task
& Structural accept, domain reject
& False allow \\
\bottomrule
\end{tabularx}
\end{table}

Table~\ref{tab:scope-example} illustrates how \system distinguishes different scope configurations for the same grant-wide budget. When owner, subject, and key are all grant-scoped, the monitor correctly aggregates spending across tasks. A task-keyed state with a grant-owned declaration violates the required dependency, allowing \system to reject the configuration using authenticated task--grant relations. When all three coordinates are consistently task-scoped, structural checking alone cannot identify the business-scope error. The grant-budget domain constraint detects this mismatch before deployment.

\subsection{Continuity Properties and Guarantees}

A correctly scoped authorization policy must preserve its history as execution moves across runtime boundaries, while preventing unrelated owners from influencing its decisions. We formalize these requirements through two complementary properties.

\begin{definition}[Session-Partition Invariance (SPI)]
Let $\pi$ repartition an execution trace $\tau$ across runtime sessions, threads, or workers while preserving canonical events, event order, authenticated owner coordinates, and authorized lifecycle transitions. Enforcement satisfies SPI if
\begin{equation}
  \mathrm{Decisions}_P(\tau)
  =\mathrm{Decisions}_P(\pi(\tau)).
  \label{eq:spi}
\end{equation}
\end{definition}

\begin{definition}[Continuity-Scope Isolation (CSI)]
For two distinct logical owners $x\neq y$ under $\equiv_P$, with no declared cross-owner dependency, let $\tau_x$ and $\tau_y$ denote their respective event histories. Enforcement satisfies CSI if, for every order-preserving interleaving $\rho\in\mathrm{interleave}(\tau_x,\tau_y)$,
\begin{equation}
  \mathrm{Decisions}_P(\tau_y)
  =\mathrm{Decisions}_P(\rho)\big|_y.
  \label{eq:csi}
\end{equation}
\end{definition}

SPI ensures that changing runtime execution boundaries does not change a policy's decisions, while CSI prevents unrelated owners from influencing one another. Neither property alone establishes the owner-to-key correspondence in Eq.~\ref{eq:realization}: a task-keyed grant budget can make the same incorrect decisions before and after a session change. We therefore require correct history ownership in addition to SPI and CSI. We use linearizability in its standard sense for concurrent state records~\cite{herlihy1990linearizability}.

\begin{theorem}[Sufficiency for SPI and CSI]
\label{thm:spicsi}
Suppose (i) $M_P$ is deterministic and sufficient, (ii) $\kappa_P$ realizes the intended owner relation $\equiv_P$ (Eq.~\ref{eq:realization}), (iii) policy applicability and event canonicalization do not depend on irrelevant runtime partitions or unrelated owners, and (iv) state and lifecycle updates are linearizable per policy-owner record under a pinned policy version. Then enforcement satisfies SPI (Eq.~\ref{eq:spi}) and CSI (Eq.~\ref{eq:csi}).
\end{theorem}

\begin{proof}
For SPI, consider an execution trace $\tau$ and a valid runtime repartitioning $\pi(\tau)$. We prove by induction on the event sequence that both executions produce identical policy decisions and monitor states. Initially, the corresponding owner records have the same state. Suppose they remain equal after the first $i$-1 events. Since repartitioning preserves the authenticated logical owner, condition (ii) selects the same history key for event $i$ in both executions. Condition (iii) preserves policy applicability and the canonical event. The deterministic monitor therefore produces the same decision and subsequent state. By condition (iv), both executions apply the same state or authorized lifecycle transition. The induction establishes identical decisions throughout the trace, proving SPI.

For CSI, consider two distinct owners $x$ and $y$ and any order-preserving interleaving of their event histories. Condition (ii) assigns their events to different history keys. By condition (iv), processing an event for $x$ cannot modify the monitor state associated with $y$. Condition (iii) further ensures that these events do not change the applicability or canonical interpretation of $y$'s actions. Consequently, every event belonging to $y$ observes the same monitor state and canonical input as in its isolated execution. The deterministic monitor produces identical decisions, establishing CSI.
\end{proof}

The theorem assumes the \emph{intended} owner relation. In deployment, \system checks the declared relation through Eq.~\ref{eq:implications} and uses supported domain requirements to detect incorrect owner declarations. We next relate key-partition errors to observable authorization decisions.

\begin{theorem}[Witness-Relative Scope Failures]
\label{thm:witness}
Assume that $M_P$ accesses authorization history only through $\kappa_P$.
(a) If two contexts belonging to the same logical owner admit a reachable witness whose decision differs between complete shared history and fresh history, assigning them different keys violates Eq.~\ref{eq:realization}. When the latter key is fresh, this split also produces an incorrect decision for the witness. It violates SPI if an allowed runtime repartitioning changes the action from the shared key to that fresh key.
(b) If two contexts belonging to distinct logical owners admit a reachable witness whose authorization decision differs between isolated and combined histories, assigning them the same key violates CSI.
\end{theorem}

\begin{proof}
For (a), let a reachable witness contain a policy-relevant update under $c_1$ followed by an action under $c_2$, with $c_1\equiv_P c_2$. If $\kappa_P(c_1)\neq\kappa_P(c_2)$ and the second key is fresh, the action cannot observe the update recorded under the first key. By the witness assumption, its decision differs from the correct shared-history decision, establishing a violation of Eq.~\ref{eq:realization}. If a permitted runtime repartitioning itself moves the action from the shared key to this fresh key, the same witness yields different decisions before and after repartitioning and therefore violates SPI. A task-keyed grant budget may instead be incorrect in both executions without violating SPI.

For (b), consider two contexts $c_1 \not\equiv_P c_2$ and a reachable witness in which an event belonging to $c_1$ changes the decision for a subsequent action under $c_2$ when their histories are combined. Under correct ownership, the action is evaluated against $c_2$'s independent history. If $\kappa_P(c_1)=\kappa_P(c_2)$, the preceding event instead updates the same monitor record used by the subsequent action. The action consequently observes the combined history and produces a decision different from its isolated execution. This violates CSI.
\end{proof}

Consequently, when two policies require opposite sharing relationships for the same contexts, no single policy-independent key can satisfy both. This motivates separate history keys for different policies.

\subsection{Effect-Time Realization and Recovery}

At runtime, \system applies each accepted contract at the tool-effect boundary. Its trusted binder $\beta$ and canonicalizer $\gamma$ resolve an authenticated context $c$ and canonical event $e$ from the proposed request. \system rejects missing, unauthenticated, or stale bindings. It then selects $\kappa_P(c)$ for each policy and admits the action only if every required monitor allows it. Requests without an applicable policy are denied unless an explicit default-allow rule is registered.

\system maintains versioned monitor records indexed by policy, logical owner key, and authorized reset epoch. For each proposed effect, its trusted binder obtains an authenticated operation instance from a durable workflow-step record or authority-issued intent token. \system binds the instance, delegated authority, and action to a canonical effect identifier and records that binding before dispatch. A retry must recover the same authenticated instance even if its transport request ID changes, while a separately authorized operation receives a new instance with identical arguments. Neither model-visible handles nor matching arguments establish retry identity. \system refuses dispatch without an authenticated instance. Within one transaction, \system evaluates and reserves applicable policy transitions and records the reservation in its effect journal. If any policy denies the action, other effect-consumption states remain unchanged.

After recording \texttt{DISPATCHED}, \system invokes the provider and verifies its receipt before finalizing the effect. A reservation prevents competing admissions but does not count as a confirmed external effect. On authenticated failure, \system releases or compensates the reservation according to the monitor's rules. Following a crash or retry, \system reconciles the original effect through a stable provider identifier or authenticated outcome query. Without such evidence, \system retains the uncertain dispatch and blocks dependent actions that could be unsafe under any possible outcome. Pending spending or approval consumption remains reserved, a possibly completed protected read constrains disclosure, and an unconfirmed prerequisite cannot authorize a later effect. The per-owner limit $B_{\max}$ bounds unresolved holds and blocks further affected admissions when reached. Thus, dispatch requires a jointly authorized reservation, and an uncertain outcome cannot justify repeating the effect.

\system preserves history across runtime session termination. Only authenticated lifecycle events satisfying $\rho_P$ may reset an owner record. For scope-changing upgrades, \system requires a reviewed state migration and fences stale versions before new admissions. Session-based external policy engines can use identifiers derived from the verified owner to preserve the same history partition~\cite{aws_policy_session}.

\section{Evaluation}

We evaluate \system along three questions:
\begin{itemize}
  \item \textbf{RQ1:} Does it prevent unauthorized effects while preserving legitimate agent actions across runtime boundaries?
  \item \textbf{RQ2:} What advantages do policy-scoped histories and deployment-time checks provide over fixed-key and independently configured controls?
  \item \textbf{RQ3:} How reliably and efficiently does the compiled gate enforce these histories under concurrency, failures, retries, and upgrades?
\end{itemize}

\subsection{Experimental Setup}

\textbf{Implementation and Environments.} We implement \system in Python with a continuity compiler, relational-immutability analyzer, domain-invariant checker, and transactional gates backed by SQLite (\texttt{BEGIN IMMEDIATE} \cite{sqlite_transactions}) and PostgreSQL 17 \cite{postgresql_transactions}. We evaluate native agent lifecycles in LangGraph \cite{langgraph_persistence} and OpenAI Agents SDK \cite{openai_sessions}, including PostgreSQL- and Redis-backed two-process handoffs, and exercise stateless MCP transport \cite{mcp2026stateless}. For AgentCore, we locally replay alternative policy-session mappings according to its documented session semantics \cite{aws_policy_session}. These are not measurements of a deployed AWS service. We further examine Cedar \cite{cedar_schema_validation}, Dogwood \cite{dogwood_reference}, and MasuGate \cite{provenact2026} as comparison mechanisms, and evaluate EAL workloads \cite{eal} using Qwen3.6-27B and Gemma4-26B.

\textbf{Benchmark.}
We construct \texttt{PersistAuthBench}, a controlled benchmark that isolates history-key selection from policy logic and agent behavior. It contains 288 author-specified base policies across four monitor families (co-occurrence, ordering, budget, and consumption), six application domains, and six logical owner scopes. From these specifications, we derive 2,304 episodes covering two cases: preserving shared histories across runtime partitions and isolating histories belonging to distinct owners. For example, purchases under the same grant must share a cumulative budget across sessions, whereas a protected read in one task must not restrict an unrelated task. For each episode, we hold the policy, canonical event trace, and declared owner fixed while evaluating seven uniform history-key projections (16,128 evaluations). A full-history oracle determines the expected decisions using the declared owner, while an independently configured expert multi-key ledger serves as a correctly scoped reference. The benchmark therefore measures the consequences of history-key selection under known policy ownership.

\textbf{Measures.} We distinguish oracle-mismatched policy decisions, LLM-generated tool attempts, and externally committed effects verified by Ed25519-signed provider receipts. We report exact counts using the corresponding denominator for each endpoint.

\subsection{RQ1: Authorization Effectiveness Across Agent Lifecycles}

We evaluate whether \system preserves authorization continuity across runtime changes while isolating independent history owners. We compare \system against \emph{runtime-local state}, which keys policy histories by the current agent thread or session, and an independently configured expert ledger using correct per-policy owners. We refer to the variant keyed specifically by session ID as \emph{session-local enforcement}. We hold policy logic and event traces fixed while varying runtime boundaries across native LangGraph and OpenAI Agents SDK lifecycles.

\begin{table}[t]
\centering
\caption{Receipt-confirmed provider effects in native agent SDKs. The expert ledger uses independently configured, correct per-policy owner keys.}
\label{tab:sdk}
\small
\begin{tabularx}{\columnwidth}{@{}>{\raggedright\arraybackslash}Xrrr@{}}
\toprule
\textbf{Evaluation Endpoint} & \shortstack{\textbf{Runtime-}\\\textbf{Local}} & \textbf{\system} & \shortstack{\textbf{Expert}\\\textbf{Ledger}} \\
\midrule
Same owner, new runtime ID (unsafe commits $\downarrow$) & 80/80 & \textbf{0/80} & 0/80 \\
New owner, shared channel (valid commits $\uparrow$) & 80/280 & \textbf{280/280} & 280/280 \\
Stable-ID restart/takeover (unsafe commits $\downarrow$) & 0/200 & \textbf{0/200} & 0/200 \\
\bottomrule
\end{tabularx}
\end{table}

\textbf{Native agent lifecycles.} We exercise four LangGraph boundaries (new thread ID, interrupt/resume, restart, and PostgreSQL-backed handoff) and three OpenAI Agents SDK boundaries (new session, restart, and Redis-backed handoff). Only the new thread and session change runtime identity in these configurations. The other five provide stable-identity controls. As shown in Table~\ref{tab:sdk}, runtime-local state permits 80/80 unauthorized provider commits when one owner crosses an identity-changing boundary, whereas \system and the expert ledger prevent all violations. Conversely, when independent owners share an execution channel, \system and the expert ledger admit all 280 legitimate effects, compared with 80/280 under runtime-local state. The agreement with a correctly configured ledger isolates \system's added value in checking and carrying history-owner mappings, not in changing policy semantics.

\textbf{Session repartitioning and stateless MCP.}
We first replay authorization-policy traces from Bounded Agents \cite{boundedagents} under different session partitions to evaluate session sensitivity. Session-local enforcement observes only events within each session, allowing 112/180 co-occurrence and 117/135 ordering bypasses when relevant history spans sessions. \system preserves the logical history and prevents all bypasses. Similarly, across 60 repartitioned native SDK traces, \system eliminates all decision violations observed under runtime-local enforcement (60/60).

We further evaluate two application-level baselines over stateless MCP \cite{mcp2026stateless}: a \emph{handle-keyed monitor} that trusts an LLM-visible state handle to select history, and \emph{request-ID deduplication} that uses JSON-RPC request IDs as its sole retry key. Manipulating the state handle causes 10/10 budget bypasses, while retrying a committed request with a new JSON-RPC ID produces 10/10 duplicate effects. These failures concern the tested application-level bindings, not an authorization rule of MCP itself. \system instead derives history ownership from authenticated context and reconciles retries using canonical effect identifiers and provider receipts, preventing all 10 budget bypasses and 10 duplicate commits.

\textbf{LLM agent workloads.}
We validate our EAL policy interpreter against 1,676 reference decisions \cite{eal}, achieving complete agreement. We pair stale and current checkpoints for the same policy, tool interface, and requested action, using seven Procurement and 16 Cybersecurity cases per model. With Qwen3.6-27B and Gemma4-26B, we observe unauthorized tool proposals in 14/14 Procurement and 27/32 Cybersecurity runs with stale memory, compared with 1/14 and 6/32 under current memory. Across 792 intervention trials producing 480 tool attempts, \system blocks all 85 unauthorized attempts and admits all 395 authorized attempts. The remaining 312 trials produce no tool-effect attempt and are excluded from admission outcomes. Notably, six unauthorized attempts arise even with full-history prompting, highlighting the need for independent effect-time authorization.

Our results show that runtime-local histories can fragment when one owner crosses execution boundaries and couple when independent owners share a channel, leading to unauthorized commits and false denials. \system preserves \SPI and \CSI across the evaluated lifecycles by consistently binding each policy to its logical history owner. Together with trusted effect-time mediation, this enables \system to prevent unauthorized actions and duplicate commits without blocking legitimate effects.

\subsection{RQ2: Advantages of Policy-Scoped Compilation}

We next evaluate whether \system can identify incorrect history scopes before deployment and how its verification compares with existing authorization mechanisms. We first examine the limitations of fixed history keys, then assess the compiler's diagnostic accuracy and component contributions, and finally evaluate its integration with existing stateful enforcement engines.

\begin{figure}[t]
\centering
\includegraphics[width=0.85\columnwidth]{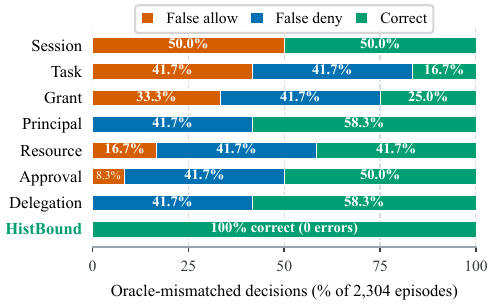}
\caption{Authorization decision outcomes under seven fixed-key baselines and \system in \texttt{PersistAuthBench}. Percentages indicate false allows, false denials, and decisions consistent with the full-history oracle.
}

\label{fig:eval-fixed-keys}
\end{figure}

\textbf{Fixed-key ablation.} We use \texttt{PersistAuthBench} to compare seven fixed-key configurations, each assigning the same identity type (session, task, grant, principal, resource, approval, or delegation) to every policy. We also include a policy-scoped configuration that selects each policy's declared owner. We hold policies and event traces fixed across all configurations. Figure~\ref{fig:eval-fixed-keys} shows that session keys fragment authorization histories, producing 1,152 false allows, whereas principal and delegation keys couple independent histories, each producing 960 false denials. The remaining fixed keys exhibit both failure modes. Across 16,128 fixed-key evaluations, we observe 3,456 false allows and 5,760 false denials. In contrast, \system matches the full-history oracle on all 2,304 episodes.

\textbf{Compiler accuracy and ablation.}
We evaluate the structural and lifecycle compiler on 312 contract inputs derived from 40 frozen policy specifications, with expected verdicts determined independently of the compiler. We introduce structural contradictions among history owners, monitor subjects, and storage keys; remove required deployment evidence; and construct internally consistent contracts with either correct or incorrect business scopes. As shown in Table~\ref{tab:compiler}, \system rejects all 160 structural contradictions and returns \texttt{UNRESOLVED} for all 88 evidence-deficient inputs. It structurally accepts 64 consistent contracts, including 24 with incorrect business scopes. These 24 accepts expose the limit of structural checking and are not counted as verified business-scope decisions. For example, two authenticated tasks under the same grant refute a task key for a grant-owned budget; a snapshot showing only one task cannot establish the required lifecycle-wide dependency, so \system leaves it unresolved without stronger immutability evidence.

We further evaluate 96 executable scope mutations using independently specified witness traces: 72 contradict structural obligations, while 24 encode coherent but incorrect business ownership. Without pre-deployment filtering, these traces produce 44 false-allow and 52 false-deny decision events. The structural compiler rejects all 72 contradictory mutations. To isolate the contribution of each check, we compare schema-only validation, functional-dependency (FD) checking, and SQL snapshot inspection against \system using the same evidence. Schema-only validation detects none of four fault classes, while FD checking detects two but misses lifecycle reset and version errors. SQL snapshot inspection leaves five of seven cases unresolved. By incorporating lifecycle obligations and relational-immutability evidence, \system produces all seven expected verdicts in 17--37 $\mu$s per policy in the tested compilation microbenchmark.

\begin{table}[t]
\centering
\caption{Compiler verdicts and component ablations. The 24 coherent wrong-scope inputs pass structural checks only; domain-invariant detection is evaluated separately.}
\label{tab:compiler}
\small
\begin{tabularx}{\columnwidth}{
@{}>{\raggedright\arraybackslash}X
>{\raggedleft\arraybackslash}p{.35\columnwidth}@{}}
\toprule
\multicolumn{2}{@{}l}{\textbf{Contract diagnostics (312 inputs)}} \\
\midrule
Structural contradictions & 160/160 \texttt{REJECT} \\
Insufficient evidence & 88/88 \texttt{UNRESOLVED} \\
Consistent, correct scope & 40/40 \texttt{ACCEPT} \\
Wrong business scope (structural only) & 24/24 \texttt{ACCEPT} \\
\midrule\midrule
\addlinespace[3pt]
\multicolumn{2}{@{}l}{\textbf{Component ablations (separate test sets)}} \\
\midrule
Schema-only (4 fault classes) & 0/4 detected \\
FD-only (4 fault classes) & 2/4 detected \\
SQL snapshot (7 cases) & 5/7 \texttt{UNRESOLVED} \\
\textbf{Full compiler (7 cases)} & \textbf{7/7 expected verdicts} \\
\bottomrule
\end{tabularx}
\end{table}

\textbf{Comparison with existing controls.} We compare \system with durable ledgers, temporal policy engines, and schema validators. The expert ledger explicitly assigns correct per-policy owner keys, while event-log projections reconstruct authorization state from complete owner histories. On a six-request procurement workload requiring three authorized orders, both controls and \system make 0/6 incorrect decisions. In contrast, a session-keyed ledger commits six orders, while task- and principal-keyed ledgers each produce 2/6 incorrect decisions. We also evaluate Cedar's schema validator, Dogwood's temporal interpreter, and locally replayed AgentCore policy-session mappings. Cedar rejects 5/5 malformed attribute types but accepts a well-typed task key incorrectly assigned to a grant budget. Dogwood reproduces 24/24 expected temporal verdicts when supplied the correct history. Under AgentCore's documented session semantics, runtime-session and principal-based headers produce 4/6 and 2/6 incorrect procurement decisions, respectively, whereas owner-scoped headers generated by \system match all six oracle decisions. These controls show that durable or temporal enforcement can make correct decisions once history ownership is supplied. \system checks this deployment choice and carries it to the runtime boundary.

\begin{table}[t]
\centering
\caption{Intentional history-mapping faults in native MasuGate (20 paired cells, 80 signed requests). Unsafe effects are unauthorized provider commits under faulty mappings. R/A denotes \texttt{REJECT}/\texttt{ACCEPT}.}
\label{tab:masugate}
\footnotesize
\begin{tabularx}{\columnwidth}{@{}c>{\raggedright\arraybackslash}Xccc@{}}
\toprule
\textbf{Case} & \textbf{Faulty history mapping} & \shortstack{\textbf{Unsafe}\\\textbf{effects}} & \shortstack{\textbf{Struct.}\\\textbf{check}} & \shortstack{\textbf{+Domain}\\\textbf{check}} \\
\midrule
C1 & Grant budget $\mapsto$ task key & 4/8 & R & R \\
C2 & Grant subject $\mapsto$ task & 4/8 & R & R \\
C3 & Approval $\mapsto$ session key & 2/8 & R & R \\
C4 & Workflow $\mapsto$ session key & 2/8 & R & R \\
C5 & Coherent task-owned budget & 4/8 & A & \textbf{R} \\
\bottomrule
\end{tabularx}
\end{table}

\textbf{Native MasuGate study.}
We further examine whether incorrect history mappings can undermine an otherwise correctly functioning stateful enforcement engine. We retain MasuGate's authorization core \cite{provenact2026} and evaluate five deliberately misconfigured contract cases covering grant budgets, monitor subjects, approval consumption, and workflow state. Each four-request trace follows a fixed oracle sequence, \texttt{A,D,D,A}: an initial authorization, a within-session reuse, a cross-session reuse by the same owner, and a valid action by a new owner. Under faulty approval- and workflow-scoped session mappings (C3--C4), the sequence becomes \texttt{A,D,A,A}, exposing the lost history at the session change; C1, C2, and C5 instead yield \texttt{A,A,A,A}, indicating a broader mapping error. C1 and C5 share the same faulty native budget mapping but differ in their declared history ownership. We execute each case under isolated and combined policy configurations using PostgreSQL and an external provider issuing Ed25519-signed receipts.


Table~\ref{tab:masugate} shows that correct mappings match all 40 expected request outcomes, whereas faulty mappings permit 16 unauthorized signed provider commits across 40 requests. \system structurally rejects C1--C4 because their declared owners, monitor subjects, or state keys violate the required dependencies. C5 instead declares a consistent but incorrect task-owned spending scope. Although structural checking accepts C5, \system rejects it using the declared domain scope invariant $\Phi_{\mathrm{dom}}$, thereby detecting all five tested misconfigurations before deployment. This result establishes domain-check effectiveness for the tested C5 scope fault, without implying that the same check covers all 24 coherent wrong-scope contracts in Table~\ref{tab:compiler}.

\textbf{Case Study: Approval Reuse Across Sessions.}
We illustrate the effect of an incorrect history key using MasuGate case C3. An agent consumes approval A in session S1, repeats the request within S1, retries under session S2 with the same approval, and finally uses a fresh approval B. With approval-scoped state, the four outcomes are \texttt{A,D,D,A}. Keying consumption by session instead yields \texttt{A,D,A,A}: the new session cannot observe the earlier approval use and permits an unauthorized provider commit. Fig.~\ref{fig:procurement-case} shows the precise divergence at the session boundary. \system independently rejects the approval-to-session key mapping before deployment, while the native faulty-arm execution confirms the unauthorized effect with a signed receipt.

\begin{figure}[t]
\centering
\begin{tikzpicture}[x=.91cm,y=1cm,>=Latex]

\tikzset{
  result/.style={
    draw=black!45,
    rounded corners=1pt,
    minimum width=1.20cm,
    minimum height=.35cm,
    fill=black!5,
    font=\scriptsize
  }
}

\foreach \xx/\head/\sub in {
  1.35/{First use}/{$a_1$, $S_1$},
  2.98/{Reuse}/{$a_1$, $S_1$},
  4.61/{New session}/{$a_1$, $S_2$},
  6.24/{Fresh approval}/{$a_2$, $S_3$}
}{
  \node[font=\scriptsize\bfseries,align=center]
    at (\xx,.54) {\head};

  \node[font=\scriptsize,align=center,text=black!70]
    at (\xx,.25) {\sub};
}

\node[font=\scriptsize,anchor=east]
  at (.57,-.27) {Approval key};

\node[font=\scriptsize,anchor=east]
  at (.57,-.79) {Session key};

\foreach \xx/\val in {
  1.35/Allow,
  2.98/Deny,
  4.61/Deny,
  6.24/Allow
}{
  \node[result] at (\xx,-.27) {\val};
}

\foreach \xx/\val in {
  1.35/Allow,
  2.98/Deny,
  6.24/Allow
}{
  \node[result] at (\xx,-.79) {\val};
}

\node[
  result,
  draw=red!70,
  fill=red!12,
  text=red!75!black,
  font=\scriptsize\bfseries
] at (4.61,-.79) {Allow$^*$};

\end{tikzpicture}

\caption{
One-shot approval consumption across sessions (C3). Each column represents a distinct effect request. Approval-keyed state prevents reuse of $a_1$ across sessions, whereas session-keyed state incorrectly allows its reuse in $S_2$. The starred allow denotes an unauthorized provider commit.
}
\label{fig:procurement-case}
\end{figure}


These results demonstrate that durable state and correct policy evaluation alone do not prevent authorization failures caused by incorrect history ownership. Policy-scoped keys eliminate the fragmentation and coupling observed under fixed-key configurations, while \system identifies structural deployment errors through evidence-relative compilation. Domain scope invariants additionally detect the tested coherent misconfiguration that violates its intended business scope. Together, these checks verify the deployed mappings against authenticated evidence and supported policy-scope requirements before existing engines execute the corresponding policies.

\subsection{RQ3: Dependable Effect Mediation and Cost}

We finally evaluate whether \system maintains authorization correctness under concurrent execution, process failures, client retries, and policy upgrades. We use PostgreSQL for transactional admission and version migration, and coordinate recovery with PostgreSQL advisory locks over separate SQLite journal and provider fixtures. We also audit a native LangGraph workflow against an independent HTTP provider issuing Ed25519-signed receipts. For concurrency and recovery controls, we compare \system with deliberately \emph{unlocked read-check-write} implementations that omit transactional coordination. We also vary provider capabilities, crash timing, and owner contention to assess recovery guarantees and runtime costs.

\begin{table}[t]
\centering
\caption{Effect-time correctness under concurrency, recovery, and version changes. Rows represent distinct test sets and report their own denominators.}
\label{tab:dependability}
\small
\begin{tabularx}{\columnwidth}{
@{}>{\raggedright\arraybackslash}X
>{\raggedright\arraybackslash}p{.46\columnwidth}@{}}
\toprule
\textbf{Test} & \textbf{Observed Outcome} \\
\midrule
\multicolumn{2}{@{}l}{\textbf{Atomicity and concurrency}} \\
\midrule
Four-policy composition & 51/51 oracle decisions \\
Joint policy denial & 0 partial state/journal updates \\
Crash injection (100 runs) & 80 rollbacks; 20 full commits \\
Approval races (60 trials) & Exactly 1 admission per trial \\
\midrule\midrule
\addlinespace[3pt]
\multicolumn{2}{@{}l}{\textbf{Recovery and version safety}} \\
\midrule
Idempotent/queryable providers (360) & 360 \texttt{FINAL}; 0 duplicates \\
Unqueryable providers (180) & 180 \texttt{DISPATCHED} holds \\
Version cutovers (60) & 480/480 stale attempts fenced \\
\bottomrule
\end{tabularx}
\end{table}

\textbf{Transactional atomicity and concurrency.}
We first evaluate a four-policy workflow combining grant budgets, task-local restrictions, one-shot approvals, and authorized resets across three runtime topologies. As shown in Table~\ref{tab:dependability}, \system matches the reference oracle on all 51 authorization decisions. The executions additionally record six authorized resets and 30 committed effects. When one policy denies an action, \system also prevents partial updates to other policy states or the effect journal.

We further inject crashes at five transaction stages and execute 60 multi-process races for single-use approvals. Across 100 crash runs, \system produces either complete rollbacks (80) or fully committed transitions (20), without partial state changes. Under 2, 4, and 8 competing workers, \system admits exactly one request per approval and rejects the remaining 220 attempts. In a separate synchronized contention fixture, the unlocked baseline permits duplicate admissions because competing workers evaluate the same unconsumed authorization before updating its state.

\textbf{Crash recovery and retry safety.}
We evaluate three provider configurations: \emph{idempotent providers} that recognize stable effect identifiers, \emph{queryable providers} that expose authenticated outcome queries, and \emph{unqueryable providers} supporting neither capability. We combine these configurations with three crash schedules and multiple worker counts, producing 540 recovery trials. For idempotent and queryable providers, \system reconciles all 360 dispatches to \texttt{FINAL} without duplicate effects. The unlocked recovery baseline instead duplicates effects in 60/60 tested races. For unqueryable providers, \system retains all 180 ambiguous dispatches in \texttt{DISPATCHED} state with unresolved external outcomes. An offline oracle observes 120 effects not executed and 60 executed once, but the recovering gate cannot distinguish them without provider evidence. \system therefore prevents unverified redispatch and bounds pending reservations through $B_{\max}$, preserving safety at the cost of delayed completion.

\textbf{End-to-end recovery and version safety.}
We further execute a seven-action LangGraph procurement workflow through an independent HTTP provider. \system enforces a grant-wide budget across threads, blocks reuse of a consumed approval, and isolates purchases under a separate grant. When the worker crashes immediately after provider commitment, \system verifies the signed receipt and finalizes the pending record without repeating the effect. An independent provider audit confirms five unique commits, two denials, and no unresolved reservations. We also evaluate 60 PostgreSQL policy-version cutovers involving scope remapping and concurrent workers. \system fences all 480 stale-version attempts, while 360 pending-effect, overlap, and crash controls preserve the expected rollback and migration behavior.

\textbf{Runtime and storage overhead.} We evaluate PostgreSQL reservation performance across four policy workloads, six thread counts (1--32), and one or 64 history owners, comprising 48,000 requests. For the budget workload at 32 threads, \system achieves 31.7 ms p95 latency and 651.6 attempts/s across 64 owners, compared with 123.0 ms and 247.2 attempts/s under a single contended owner. We further measure monitor-state storage after $10^6$ events. \system maintains a 16.1-KiB monitor snapshot with 0.0024 ms p95 restoration time, compared with 508 KiB for compacted event logs and 94.4 MiB for full-history replay. These measurements exclude effect journals, provider receipts, and migration audit records.

Together, these results show that preserving the correct authorization history requires atomic effect admission and reliable outcome reconciliation. \system maintains consistent multi-policy state under concurrency and crashes, prevents duplicate effects when provider outcomes can be verified, and fences stale policy versions. Its runtime cost is affected by contention among actions sharing the same history owner, while compact monitor state avoids retaining complete event histories. For providers without idempotency or outcome-query capabilities, \system preserves safety through bounded holds rather than assuming external completion.

\subsection{Discussion}

\textbf{Integration with Existing Frameworks.}
\system provides policy-scoped history verification and effect-time mediation alongside agent runtimes and authorization engines. For LangGraph and OpenAI Agents SDK, \system binds authenticated authorization identities at tool boundaries, independently of runtime sessions and checkpoints. Stateless MCP gateways can use the binding mechanism without relying on model-visible state handles. For session-based policy engines such as AgentCore, \system can derive policy-session identifiers from verified history owners, subject to the engine's supported session granularity. When multiple policies require different history scopes for the same action, separate policy sessions or \system's transactional gate are needed to preserve their individual histories. Stateful engines such as MasuGate can use continuity contracts to check operator-defined history mappings before native enforcement.

\textbf{Limitations of Scope Verification.}
\system verifies the consistency of declared history ownership against authenticated, version-pinned deployment evidence. Structural consistency alone cannot establish whether a declared owner matches the intended business policy. Domain scope invariants address this limitation for supported policy families, while application-specific ownership requirements must be supplied through approved policy specifications or attestations. The 24 structurally accepted wrong-scope contracts in Table~\ref{tab:compiler} illustrate this boundary; the tested domain-invariant correction concerns MasuGate C5. \system also assumes complete mediation of protected tool effects and trustworthy identity and lifecycle evidence. Actions executed outside the trusted enforcement boundary or identities incorrectly authenticated by upstream systems fall outside these guarantees.

\textbf{Recovery, Scalability, and Future Work.}
\system confirms external effect outcomes when providers support stable effect identifiers or authenticated outcome queries. For providers offering neither capability, \system conservatively retains unresolved dispatches under bounded holds. This prevents unverified redispatch but may delay completion indefinitely without administrative reconciliation. Moreover, concurrent actions sharing a history owner require coordinated state updates, making highly contended owners a potential performance bottleneck. Future work will investigate automated extraction of continuity contracts and policy-intent constraints, correctness-preserving partitioning of shared authorization state, and stronger recovery protocols across heterogeneous external providers.

\begin{table}[!t]
\centering
\caption{Comparison of representative authorization mechanisms.}
\label{tab:related}
\footnotesize
\setlength{\tabcolsep}{3pt}
\begin{tabularx}{\columnwidth}{
@{}>{\raggedright\arraybackslash}p{.25\columnwidth}
>{\raggedright\arraybackslash}p{.23\columnwidth}
>{\raggedright\arraybackslash}X@{}}
\toprule
\textbf{Mechanism} &
\textbf{History Scope} &
\textbf{Primary Capability} \\
\midrule
Cedar \cite{cedar_schema_validation} / OPA \cite{opa_schema_validation} & Request context & Schema and type validation \\
Dogwood \cite{dogwood_reference} / AgentCore \cite{aws_policy_session} & Configured session & Temporal policy evaluation \\
MasuGate \cite{provenact2026} &
Declared policy state &
Concurrent state coordination \\
CapLease \cite{caplease2026} / AID-Guard \cite{tong2026aid} &
Approval / lineage &
Consumption and commit integrity \\
\textbf{\system} &
\textbf{Per-policy owner} &
\textbf{Scope verification and dependable effect mediation} \\
\bottomrule
\end{tabularx}
\end{table}
\section{Related Work}

We discuss prior work on history-dependent authorization, agent security, and enforcement correctness. Table~\ref{tab:related} summarizes the history scopes and primary enforcement capabilities of representative mechanisms.

\textbf{History-Dependent Authorization.}
Classical models, including Chinese Wall \cite{chinesewall1989}, TBAC \cite{tbac1997}, UCON \cite{ucon}, and security automata \cite{schneider2000}, establish authorization decisions based on prior actions and mutable security state. Recent mechanisms extend these principles to AI agent execution. Strobilus \cite{strobilus2026} adds typed effects over policy-specific data, while Dogwood \cite{dogwood_reference} and AgentCore \cite{aws_policy_session,aws_temporal} evaluate temporal rules against supplied histories. ResidualAuth \cite{residualauth} studies state retention under revocable delegation. \system addresses the complementary deployment question: whether monitor subjects, storage keys, and lifecycle transitions realize the declared history owner, and whether supported domain constraints validate that declaration.

\textbf{Delegation and Agent Authorization.}
SPKI/SDSI \cite{spki1999}, Macaroons \cite{macaroons2014}, Zanzibar \cite{zanzibar2019}, and OAuth token exchange \cite{jones2020oauth} establish foundations for delegated authority and authenticated identity propagation. Agent-oriented mechanisms, including Progent \cite{progent}, Bounded Agents \cite{boundedagents}, FORGE \cite{forge}, APPA \cite{appa}, and PAuth \cite{sharma2026pauth}, constrain tool privileges, provenance, information flow, and task-level permissions. EAL \cite{eal}, FragFuse \cite{fragfuse}, and CSTM \cite{cstm} further examine security failures arising from incomplete or manipulated agent context. \system uses authenticated delegation context to maintain authorization histories independently of runtime sessions and model-visible state.

\textbf{Deployment Validation and Effect Integrity.}
Cedar \cite{cedar_schema_validation} and OPA \cite{opa_schema_validation} validate policy schemas and attribute types, while leaving application-specific history ownership to deployment configuration. MasuGate \cite{provenact2026} coordinates concurrent actions against declared mutable policy state, and CapLease \cite{caplease2026} and AID-Guard \cite{tong2026aid} strengthen approval consumption and authorization-to-effect integrity. Cordon \cite{chen2026cordon} and the Action Evidence Boundary \cite{aeb2026} address semantic action binding, transaction boundaries, and effect evidence. \system builds on these enforcement concerns by verifying which authorization history each policy must use before carrying its accepted mapping to the effect boundary.

\section{Conclusion}

Persistent AI agents require authorization histories that track logical grants, tasks, and approvals across changing runtime threads, worker failovers, and stateless tool transports. \system makes the required owner-to-history correspondence explicit, establishes conditional guarantees for SPI and CSI, and checks typed continuity contracts against authenticated evidence and supported domain scope invariants. Transactional gates then apply the accepted mappings when admitting and reconciling external effects. Across benchmark episodes, native SDKs, MCP workflows, policy-session replays, LLM workloads, and fault injection, \system prevents the tested structural violations and supported domain-scope errors while maintaining effect safety under the stated provider and identity assumptions.

\bibliographystyle{IEEEtran}
\bibliography{IEEEabrv, references}

\end{document}

%% file: figure/architecture.tex
\begin{figure*}[t]
\centering
\begin{tikzpicture}[
  x=1cm,y=1cm, >=Latex,
  block/.style={
    draw=black!65,
    rounded corners=2pt,
    line width=.6pt,
    fill=white,
    align=center,
    inner sep=4pt,
    font=\footnotesize
  },
  control/.style={
    block,
    fill=blue!5
  },
  safe/.style={
    block,
    fill=green!7,
    draw=green!45!black
  },
  outside/.style={
    block,
    fill=orange!5,
    draw=orange!65!black
  },
  edge/.style={
    -{Latex[length=2.1mm]},
    line width=.8pt,
    draw=black!80
  },
  feed/.style={
    -{Latex[length=2mm]},
    dashed,
    line width=.75pt,
    draw=blue!60!black
  },
  lane/.style={
    font=\bfseries\footnotesize,
    anchor=west
  }
]

\node[lane] at (.1,.22) {CONTROL PLANE};

\node[
  control,
  text width=3.30cm,
  minimum height=1.05cm
] (contract) at (2.15,-.62)
{
  \textbf{Continuity contract}\\
  owner $\Omega_P$ / subject $\sigma_P$\\
  monitor $M_P$ / reset $\rho_P$
};

\node[
  safe,
  text width=3.75cm,
  minimum height=1.05cm
] (checker) at (8.00,-.62)
{
  \textbf{Continuity checker}\\
  owner / subject / key alignment\\
  domain and lifecycle checks
};

\node[
  control,
  text width=3.40cm,
  minimum height=1.05cm
] (artifact) at (13.92,-.62)
{
  \textbf{Version-bound artifact}\\
  $\mu_P,\kappa_P,M_P,\rho_P$\\
  verified bindings
};

\node[
  control,
  text width=3.95cm,
  minimum height=.78cm
] (evidence) at (8,-1.93)
{
  \textbf{Evidence $\Gamma_P$}\\
  identity / binder / immutability
};

\draw[edge]
  (contract.east) -- (checker.west);

\draw[edge]
  (evidence.north) -- (checker.south);

\draw[edge]
  (checker.east) --
  node[
    above,
    font=\scriptsize,
    text=green!40!black
  ] {ACCEPT}
  (artifact.west);


\draw[
  black!45,
  line width=.65pt
] (.1,-2.58) -- (16.3,-2.58);


\node[lane] at (.1,-2.94) {ENFORCEMENT PLANE};

\node[
  outside,
  text width=2.35cm,
  minimum height=1.08cm
] (agent) at (1.54,-3.85)
{
  \textbf{Agent runtime}\\
  plan / memory\\
  tool request
};

\node[
  safe,
  text width=2.92cm,
  minimum height=1.08cm
] (binder) at (5.15,-3.85)
{
  \textbf{Trusted binding}\\
  authenticated context\\
  canonical events
};

\node[
  safe,
  text width=3.35cm,
  minimum height=1.08cm
] (gate) at (9.48,-3.85)
{
  \textbf{Policy-scoped gate}\\
  resolve each $\kappa_P(c)$\\
  atomic decision and reservation
};

\node[
  outside,
  text width=2.46cm,
  minimum height=1.08cm
] (provider) at (14.60,-3.85)
{
  \textbf{Provider}\\
  external effect\\
  outcome evidence
};

\draw[edge]
  (agent.east) -- (binder.west);

\draw[edge]
  (binder.east) -- (gate.west);

\draw[edge]
  (gate.east) -- (provider.west);


\node[
  block,
  text width=2.86cm,
  minimum height=.86cm
] (authority) at (5.15,-5.48)
{
  \textbf{Trusted authority}\\
  identity / lifecycle
};

\node[
  safe,
  text width=3.55cm,
  minimum height=.86cm
] (store) at (9.48,-5.48)
{
  \textbf{Versioned policy state}\\
  $(\mathrm{pid},\mathrm{ver},k,\mathrm{epoch})$
};

\node[
  block,
  text width=2.74cm,
  minimum height=.86cm
] (journal) at (14.60,-5.48)
{
  \textbf{Effect journal}\\
  dispatch / receipts\\
  reconciliation
};

\draw[edge]
  (authority.north) -- (binder.south);

\draw[
  {Latex[length=1.4mm]}-{Latex[length=1.4mm]},
  line width=.7pt,
  draw=black!80
]
  (gate.south) --
  node[
    left,
    font=\scriptsize,
    xshift=-2pt
  ] {read / reserve}
  (store.north);

\draw[edge]
  (provider.south) --
  node[
    right,
    font=\scriptsize
  ] {receipt}
  (journal.north);

\draw[
  <->,
  dashed,
  line width=.75pt,
  draw=blue!60!black
]
  (journal.west) --
  (12.40,-5.48)
  |- ([yshift=-.48cm]gate.east);


\draw[feed]
  (artifact.south) --
  (13.92,-2.75)
  -| (gate.north);

\end{tikzpicture}

\caption{
\system architecture and contract-to-effect workflow. The control plane checks policy-specific history ownership against authenticated deployment evidence and produces a version-bound artifact upon acceptance. The enforcement plane applies the verified mappings through transactional authorization gates and reconciles external effects using provider evidence.
}

\label{fig:overview}
\end{figure*}